\documentclass[letterpaper, 10pt, conference]{ieeeconf}   

\IEEEoverridecommandlockouts                              

\usepackage{amsmath}      
\usepackage{amsfonts}     
\usepackage{amssymb}      
\usepackage{graphicx}     
\usepackage{booktabs}     
\usepackage{threeparttable} 
\usepackage{multirow}     
\usepackage{tabularx}     
\usepackage{makecell}     
\usepackage{bm}           
\usepackage{siunitx}      
\usepackage{tikz}         
\usetikzlibrary{arrows.meta,decorations.pathreplacing,positioning,calc} 
\definecolor{primeNavy}{HTML}{66280C}
\definecolor{primeSteel}{HTML}{3576AE}
\definecolor{primeCyan}{HTML}{E9CB8E}
\definecolor{primeSignal}{HTML}{A5663A}
\definecolor{lalTwilight}{HTML}{66280C}
\definecolor{lalNavy}{HTML}{3576AE}
\definecolor{lalRoyal}{HTML}{68AEC9}
\definecolor{lalYellow}{HTML}{E9CB8E}
\definecolor{lalCream}{HTML}{A9D8DE}

\newcommand{\windowblock}[4]{%
  \foreach \offset in {0,16.5}{%
    \foreach \i in {0,...,2}{%
      \draw[fill=#3,draw=#4,line width=.5pt] ({#1+\offset+\i*2.5},#2) rectangle ++(2.5,3);%
    }%
  }%
  \node[text=#4] at ({#1+12},{#2+1.5}) {$\cdots$};%
}
\newcommand{\compactrow}[4]{%
  \windowblock{#1}{#2}{#3}{#4}%
  \windowblock{#1+30}{#2}{#3}{#4}%
}
\DeclareSIUnit\GB{GB}
\DeclareSIUnit\mega{M}
\DeclareSIUnit{\FLOPS}{FLOPs}
\DeclareSIUnit{\Mparam}{M}
\DeclareSIUnit{\kparam}{K}
\usepackage[hidelinks]{hyperref} 
\hypersetup{
  pdftitle={PRIME: Predictive Real-Time Inertial Motion Estimation},
  pdfauthor={I-Hao Lu, Dongsoo Han},
  pdfkeywords={inertial forecasting, inertial odometry, dense motion prediction, diffusion training, edge inference}
}

\title{\LARGE \bf
PRIME: Predictive Real-Time Inertial Motion Estimation }

\author{I-Hao Lu and Dongsoo Han\\
School of Computing, Korea Advanced Institute of Science and Technology (KAIST), Daejeon, South Korea\\
\texttt{jacklu333333@kaist.ac.kr}, \texttt{ddsshhan@kaist.ac.kr}}

\begin{document}

\maketitle
\thispagestyle{empty} \pagestyle{empty}

\begin{abstract}
  Recent learning-based Inertial Measurement Unit (IMU) estimators reconstruct motion over already-observed intervals, whereas dense forecasting of future platform ego-motion remains less explored. We introduce PRIME, a single-pass dense inertial forecaster that maps a \qty{1}{\second} observed IMU window to the subsequent \qty{1}{\second} linear-velocity sequence (\num{100} samples), together with auxiliary angular-rate predictions. PRIME combines a Mamba-2 sequence model with diffusion-schedule noisy-input training and adversarial temporal regularization. Under one timestamp-aligned subsequent-window protocol, PRIME achieves RoNIN Seen ATE of \qty{3.84}{\meter} and Unseen ATE of \qty{4.88}{\meter}, the lowest Unseen mean among the compared forecasting adaptations. With one shared checkpoint across pedestrian and quadruped regimes, it achieves the lowest mean RTE on all three Hybrid datasets, dataset-macro ATE of \qty{3.45}{\meter} with RTE of \qty{2.19}{\meter}, and the lowest GrandTour ATE of \qty{2.15}{\meter} with RTE of \qty{0.76}{\meter}. Where a sparse single-displacement estimator leads in absolute trajectory error, PRIME retains the full \num{100}-sample temporal resolution at \qty{47}{\percent} fewer parameters. On a Jetson Orin Nano at \qty{15}{\watt}, all \num{200} measured forecasts complete inside each \qty{10}{\ms} IMU period, taking \qty{6.73}{\ms} on average and \qty{6.86}{\ms} at maximum, which leaves at least \qty{3.14}{\ms} slack with only \qty{0.13}{\ms} between mean and maximum. These results establish dense future ego-motion forecasting as a practical deadline-compatible prediction primitive for IMU-only robotic systems.
\end{abstract}

\section{Introduction}

\begin{figure}[t]
  \centering
  \begin{tikzpicture}[
  	x=1mm,y=1mm,
  	font=\fontsize{7}{8}\selectfont,
  	every node/.style={inner sep=1pt},
  	line join=round,line cap=round,
  	flow/.style={
  	draw=lalTwilight,
  	dashed,
  	line width=.65pt,
  	-{Stealth[length=1.5mm,width=1.4mm]}
  	},
  	brace/.style={
  			decorate,
  			decoration={brace,amplitude=2pt},
  			line width=.5pt
  		}
  	]
  	\path[use as bounding box] (-1,-5) rectangle (85,60);

  	\filldraw[fill=lalYellow!28,draw=lalYellow!70!black,line width=.8pt]
  	(12,33) rectangle (36,41);

  	\filldraw[fill=lalTwilight,draw=lalTwilight,line width=.8pt]
  	(36,41) -- (66,33) -- (42,33) -- (36,34.5) -- cycle;

  	\compactrow{12}{51}{lalCream}{lalNavy!60}
  	\compactrow{12}{41}{lalCream}{lalNavy!60}
  	\compactrow{12}{30}{lalRoyal!12}{lalNavy}
  	\compactrow{12}{21}{lalRoyal!12}{lalNavy}

  	\node[align=center,fill=lalYellow!28] at (24,37)
  	{Traditional\\approach};

  	\node[text=white] at (45,36) {Ours};
  	\draw[flow] (12,41) -- (42,33);
  	\draw[flow] (36,41) -- (66,33);

  	\draw[brace] (12,56) -- (36,56)
  	node[midway,above=2pt] {Observed $W_1$};

  	\draw[brace] (42,56) -- (66,56)
  	node[midway,above=2pt] {Subsequent $W_2$};

  	\draw[brace] (8,40.5) -- (8,54.5);
  	\node[rotate=90] at (3,47.5) {IMU Timeline};

  	\draw[brace] (8,20.5) -- (8,33.5);
  	\node[rotate=90] at (3,27) {Estimation};

  	\draw[brace] (70,54.5) -- (70,40.5);
  	\node[align=center] at (78.5,47.5)
  	{$\vec{a},\,\vec{\omega}$};

  	\draw[brace] (70,33.5) -- (70,20.5);
  	\node[align=center] at (78.5,27)
  	{$\vec{v},\,\vec{\omega}$\\
  		$\vec{\omega},\,\sigma$};

  	\node[rotate=0] at (3,16) {Traditional};

  	\draw[line width=.5pt] (10,19) -- (68,19);
   	\draw[fill=lalYellow!28,draw=lalYellow!70!black,line width=.5pt]
  	(12,16) rectangle (36,19);
  	\node[align=center] at (24,17.5)
  	{$W_1$ buffer latency};
  	\draw[fill=lalRoyal!20,draw=lalNavy,line width=.5pt]
  	(36,16) rectangle (43,19);
  	\node[align=center] at (39.5,17.5)
  	{latency};

  	\draw[fill=lalYellow!28,draw=lalYellow!70!black,line width=.5pt]
  	(36,13) rectangle (60,16);
  	\node[align=center] at (48,14.5)
  	{$W_2$ buffer latency };
  	\draw[fill=lalRoyal!20,draw=lalNavy,line width=.5pt]
  	(60,13) rectangle (67,16);
  	\node[align=center] at (63.5,14.5)
  	{latency};

  	\draw[line width=.5pt] (10,10) -- (68,10);
   	\node[rotate=0] at (3,7) {Ours};

  	\draw[fill=lalRoyal!20,draw=lalNavy,line width=.5pt]
  	(36,7) rectangle (41,10);

  	\node[align=center] (processtext) at (50,7.5)
  	{Process\\$\approx$7 ms};

  	\draw[fill=lalRoyal!20,draw=lalNavy,line width=.5pt]
  	(60,4) rectangle (65,7);

  	\draw[{Stealth[length=1.5mm,width=1.4mm]}-, line width=.5pt]
  	(41,8.5) -- (processtext.west);

  	\draw[-{Stealth[length=1.5mm,width=1.4mm]}, line width=.5pt]
  	(processtext.east) -- (60,5.5);

  	\draw[lalTwilight!50,densely dashed,line width=.5pt]
  	(68,0) -- (68,56);
  	\draw[lalTwilight!50,densely dashed,line width=.5pt]
  	(42,0) -- (42,56);

  	\node[anchor=west,align=left] at (68,7)
  	{$W_3$ onset\\(t=2.0s)};

  	\node[anchor=west,align=left] at (42,-1)
  	{$W_2$ onset\\(t=1.0s)};

  \end{tikzpicture}
  \caption{\textbf{Complete-window availability:} a retrospective $W_2$ estimate follows acquisition, while PRIME forecasts $W_2$ from $W_1$ before its first sample.}
  \label{fig:prediction_diagram}
\end{figure}
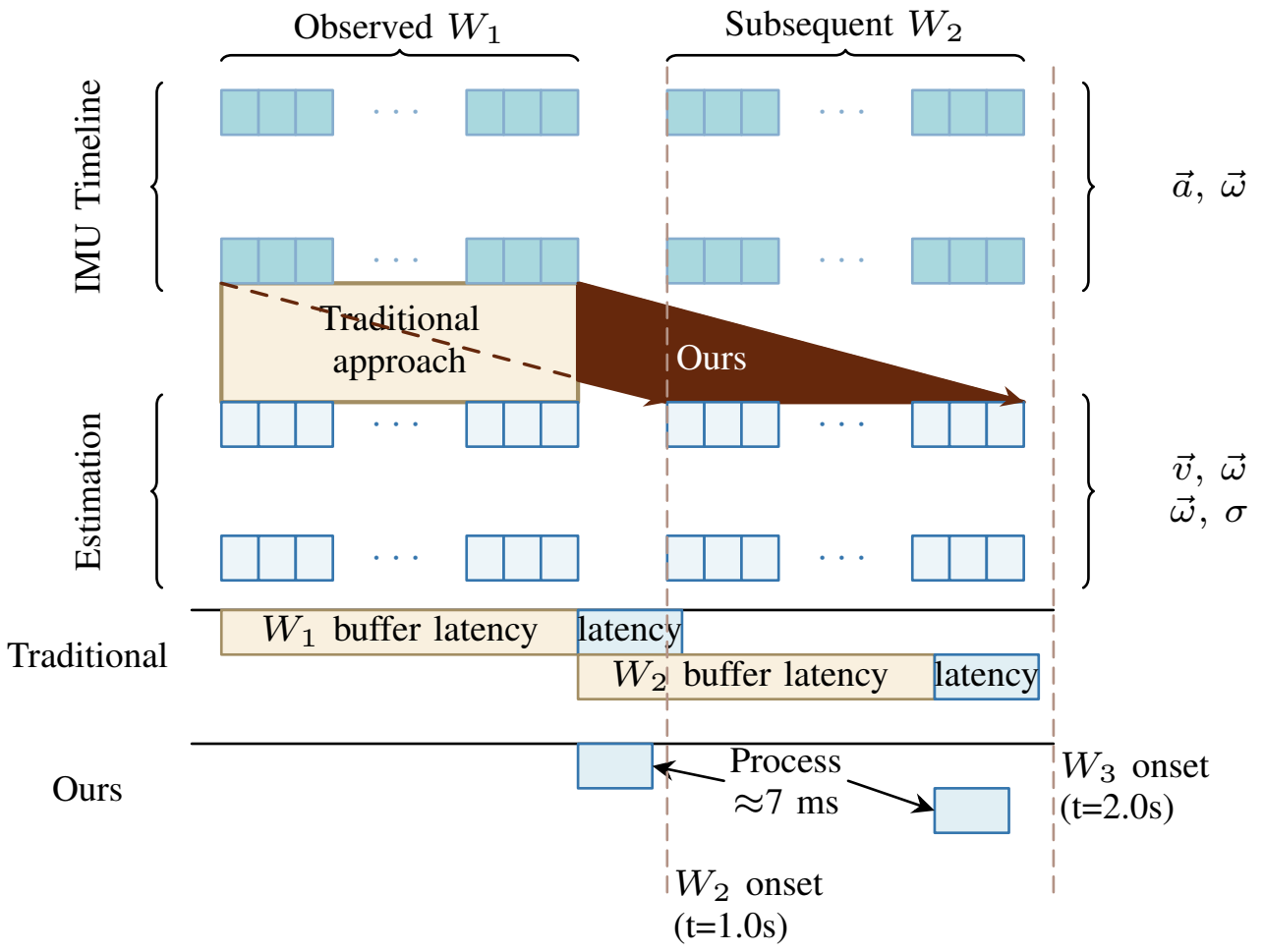

Inertial Measurement Units (IMUs) are fundamental components in robotic systems~\cite{forster2016manifold,li2013high,qin2018vins}, providing high-frequency acceleration $\vec{a}\in\mathbb{R}^{3}$ and angular velocity $\vec{\omega}\in\mathbb{R}^{3}$ essential for dead reckoning. Each IMU sample pairs linear acceleration $\vec{a}$ from the accelerometer with angular velocity $\vec{\omega}$ from the gyroscope, as illustrated in \autoref{fig:prediction_diagram}; downstream estimators map these signals to linear velocity $\vec{v}\in\mathbb{R}^{3}$, with $\sigma$ denoting uncertainty outputs where applicable, while $\omega$ without the vector arrow denotes an orientation estimate. Integrating these raw signals is prone to unbounded drift from accumulating bias and noise~\cite{woodman2007introduction,chatfield1997fundamentals,thrun2002probabilistic}.

For decades, inertial navigation has relied on the Kalman Filter (KF)~\cite{li2012improving,hesch2013consistency} and its variants~\cite{mourikis2007multi,barrau2016invariant}, which fuse motion models with sensor observations. To bound drift, classical pipelines employ heuristics such as Zero Velocity Updates (ZUPT)~\cite{foxlin2005pedestrian,skog2010zero}. While efficient, these classical approaches rely on linearized approximations and struggle to model the complex noise profiles and high-dynamic motions typical of real-world environments~\cite{wisth2019robust,brossard2020ai}.

Recently, deep learning has emerged as a compelling alternative~\cite{Chen_Lu_Markham_Trigoni_2018,9196860,liu2020tlio,rao2022ctin,teng2025diffusionimu,chen2024deep}, learning non-linear mappings from raw inertial signals. Most inertial-odometry methods, however, estimate motion over an observed or current interval rather than forecasting a dense subsequent trajectory. Causal filters can update online as measurements arrive, so buffer duration becomes part of the delay. The distinction here is latency: a future trajectory aids planning only if available before its IMU measurements are observed.

Trajectory forecasting in vision~\cite{martinez2017human,gupta2018social,chen2023humanmac} motivates predicting motion before it is observed, while IMU-based forecasting has also been explored for human-motion prediction~\cite{zhang2023mofcnet}. PRIME instead addresses dense inertial odometry across pedestrian and robotic motion. Given the current IMU window, \textbf{PRIME} (\textbf{P}redictive \textbf{R}eal-Time \textbf{I}nertial \textbf{M}otion \textbf{E}stimation) predicts the \textit{subsequent} \qty{1}{\second} linear- and angular-velocity sequence with a diffusion-trained forecaster in one forward pass, before those IMU samples are acquired. PRIME therefore complements causal estimation: measurement-informed estimators recover observed or current motion, whereas PRIME provides advanced dense motion forecasting.

Fast, accurate motion prediction is needed to enable reactive and safe navigation~\cite{isleyen2023feedback}; planners explicitly consume predicted future states~\cite{degroot2024probabilistic,li2026causal}, and autonomous systems broadly forecast the future to aid decision-making~\cite{weng2021spf2}. PRIME targets the upstream prediction layer: the scientific question is whether a dense future ego-motion preview can be produced before the corresponding IMU measurements arrive, with sufficient trajectory fidelity and compute efficiency to serve as a planner or controller prior. We therefore evaluate forecast quality and availability independently of any particular downstream controller, avoiding conflation with application-specific dynamics, objectives, and tuning.

The primary contributions of this work are as follows:
\begin{itemize}
  \item We formulate dense subsequent-window inertial-odometry forecasting, predicting a complete future platform linear-velocity sequence from the preceding \qty{1}{\second} IMU window in one forward pass, with angular rate treated as an auxiliary output.
  \item We develop a Mamba-2-based dense forecasting system with diffusion-schedule noisy-input training and adversarial temporal regularization; controlled ablations show that both training mechanisms materially improve forecasting accuracy under the fixed PRIME architecture.
  \item We characterize deadline-compatible edge inference: at \qty{15}{\watt}, PRIME produces a dense \num{100}-frame future sequence in \qty{6.73}{\ms} on average and \qty{6.86}{\ms} at maximum, within one \qty{10}{\ms} IMU period in every measured run.
\end{itemize}

\section{Related Work}
\label{sec:related_work}

\paragraph{Classical Methods}
The foundation of inertial navigation is rooted in recursive Bayesian estimation, primarily the KF~\cite{li2012improving,hesch2013consistency} and its extended variants (EKF)~\cite{mourikis2007multi,barrau2016invariant}. These approaches fuse kinematic models with high-frequency IMU observations. To bound the inevitable drift caused by sensor noise, classical pipelines routinely employ heuristic constraints, such as Zero Velocity Updates (ZUPT)~\cite{foxlin2005pedestrian,skog2010zero}, to reset errors when stationary. While transparent and efficient, these linearized filters struggle with non-linear dynamics and MEMS noise in highly dynamic motion. Classical propagation has near-zero delay but substantially degraded accuracy. A single well-tuned setting transfers poorly across mountings, whereas learned models suppress drift across regimes. PRIME addresses a different regime: rather than recursively estimating the current state from newly arrived measurements, it predicts a finite future velocity window from recent IMU history.

\paragraph{Learning-Based Methods}
Recent learning-based architectures map raw inertial signals directly to trajectories. IONet~\cite{Chen_Lu_Markham_Trigoni_2018} uses a recurrent network to regress relative motion from segmented IMU windows. RoNIN~\cite{9196860} introduces a heading-agnostic coordinate frame with ResNet, LSTM, and TCN variants to regress velocity from raw IMU sequences. TLIO~\cite{liu2020tlio} couples a convolutional displacement and covariance estimator with an EKF for tightly learned inertial odometry. These models estimate motion over already-observed intervals. The distinction relevant to PRIME is temporal: conventional estimators infer observed or current motion, whereas PRIME predicts a complete subsequent interval before its IMU measurements are available.

\paragraph{IMU-Based Motion Forecasting}
MoFCNet~\cite{zhang2023mofcnet} demonstrates that historical IMU measurements can be used to forecast future articulated human motion, motivated by reducing the delay between wearer motion and exoskeleton assistance. Its two-stage formulation first forecasts future IMU measurements, joint positions, and joint velocities, and subsequently regresses these quantities to future 3D human pose. While this establishes the value of inertial motion forecasting, its output is morphology-specific articulated pose evaluated using joint-rotation error. In contrast, PRIME targets platform ego-motion: a dense sequence of future linear and angular velocities for inertial odometry. This enables evaluation across pedestrian and quadruped regimes (\autoref{tab:novelty_positioning}). 
\begin{table}[t]
    \centering
    \vspace*{5pt}
    \caption{\textbf{Native IMU-only problem formulations.} MoFCNet forecasts future articulated human motion, whereas PRIME targets dense future platform ego-motion for inertial odometry; the angular-rate channel in PRIME is auxiliary rather than a separate accuracy claim.}
    \label{tab:novelty_positioning}
    \scriptsize
    \setlength{\tabcolsep}{2.2pt}
    \begin{tabular*}{\columnwidth}{@{}l @{\extracolsep{\fill}} lccccc@{}}
        \toprule
        \textbf{Method} & \textbf{Target} & \textbf{Regime} & \textbf{Den.} & \textbf{Ang.v.} & \textbf{Gen.} & \textbf{1-pass} \\
        \midrule
        IONet & rel.\ motion & Observed & $\times$ & sparse & --- & \checkmark\ causal \\
        TLIO & displ.+cov. & Observed & $\times$ & $\times$ & --- & \checkmark\ causal \\
        RoNIN & velocity (obs.) & Observed & \checkmark & $\times$ & --- & \checkmark\ causal \\
        CTIN & vel.+uncert. & Observed & \checkmark & $\times$ & --- & \checkmark\ causal \\
        MoFCNet & human pose & Future & \checkmark & $\times$ & --- & \checkmark\ loop \\
        DiffusionIMU & traj.\ denoise & Observed & \checkmark & $\times$ & 100-step & $\times$ 920\,ms \\
        iMoT & velocity & Observed & \checkmark & $\times$ & --- & \checkmark\ causal \\
        EqNIO & 1 displ. & Observed & $\times$ & $\times$ & --- & \checkmark\ causal \\
        PRIME & future $\mathbb{R}^{6\times100}$ vel.\ & Future & \checkmark & \checkmark\ aux. & train-only & \checkmark\ 6.73\,ms \\
        \bottomrule
    \end{tabular*}
    \vspace*{-5pt}
\end{table}

\paragraph{Transformer and Equivariant Odometry}
CTIN~\cite{rao2022ctin} proposes a contextual transformer network that captures local and global temporal dependencies for velocity and uncertainty estimation. iMoT~\cite{nguyen2025imot} models long-range dependencies with an inertial motion transformer. EqNIO~\cite{jayanth2025eqnio} introduces subequivariance under rotations about the gravity axis for heading generalization; natively, it emits a single displacement, sacrificing dense temporal resolution.

\paragraph{Generative Methods}
In the inertial domain, DiffusionIMU~\cite{teng2025diffusionimu} applies a diffusion process with iterative motion refinement to denoise inertial trajectories, yielding accurate reconstructions at the cost of \num{100} inference steps in its original configuration. This generative use targets offline refinement or retroactive smoothing, not future-window forecasting. Unlike this retrospective refinement, PRIME conditions on the current window to forecast the subsequent \qty{1}{\second} sequence in one evaluation (\autoref{tab:diffusion_steps_tradeoff}), using diffusion only as training-time regularization.

\paragraph{Forecasting Adaptations}
Existing inertial-odometry estimators natively target observed or current motion, and no prior work systematically converts them to future-window forecasting. MoFCNet is not such a conversion: it forecasts articulated human pose rather than platform ego-motion. As an evaluation contribution, we adapt nine odometry architectures spanning recurrent, convolutional, residual, transformer, diffusion-based, and equivariant designs to the subsequent-window target under one shared harness. \autoref{tab:ronin_comprehensive} separates replicated estimation performance from forecasting-adapted performance, isolating the effect of the temporal target shift within each architecture. We position PRIME as IMU-only positioning without exteroceptive aiding, complementary to Visual-Inertial Odometry (VIO) such as ORB-SLAM3~\cite{campos2021orbslam3} and VINS-Fusion~\cite{qin2019vinsfusion}, which is often limited by visual availability and mounting.

\section{Methodology}
\label{sec:methodology}

We formulate inertial motion forecasting as conditional future-sequence prediction. PRIME applies diffusion-schedule corruption to inertial sequences as training-time regularization and separately uses a conditional adversarial objective inspired by diffusion-noise adversarial training~\cite{wangdiffusion}. The discriminator is timestep-independent and sees only clean sequences, whereas diffusion corruption is applied to the forecaster during training. Following the heading-agnostic preprocessing of RoNIN~\cite{9196860}, observed IMU signals are filtered in a gravity-aligned frame before the network. This normalization uses only quantities available from the observed input at inference, never future-window measurements or ground truth.

\subsection{Framework}
\label{subsec:frame_work}

\begin{figure}[t]
\centering
\vspace*{1pt}
\begin{tikzpicture}[
  x=1mm, y=1mm,
  font=\scriptsize,
  every node/.append style={align=center},
  iobox/.style={fill=primeNavy, text=white, rounded corners=1pt, line width=0.5pt,
      draw=primeNavy, minimum height=13mm},
  denbox/.style={fill=primeSteel!5, draw=primeSteel, line width=0.7pt, rounded corners=2pt},
  mblk/.style={fill=primeSteel!14, draw=primeSteel, line width=0.6pt, rounded corners=1pt,
      font=\fontsize{6}{7}\selectfont, minimum height=6mm},
  tnode/.style={fill=primeSteel!10, draw=primeSteel, line width=0.6pt, rounded corners=1pt,
      font=\fontsize{6}{7}\selectfont, minimum height=3.5mm},
  cbox/.style={fill=white, draw=primeSteel!70, line width=0.6pt, rounded corners=1pt,
      font=\fontsize{6}{7}\selectfont, minimum height=8mm},
  lbox/.style={fill=primeSteel!6, draw=primeSteel, line width=0.6pt, rounded corners=1pt,
      font=\fontsize{6}{7}\selectfont, minimum height=7mm},
  data/.style={line width=0.9pt, primeNavy, -{Stealth[length=1.9mm, width=1.4mm]}},
  plain/.style={line width=0.6pt, primeNavy},
  cond/.style={line width=0.6pt, primeSteel, dash pattern=on 1.8mm off 1.2pt,
      -{Stealth[length=1.3mm, width=1.1mm]}},
  band/.style={fill=primeSteel!4, draw=primeSteel!25, line width=0.5pt, rounded corners=2pt},
  dashsep/.style={line width=0.6pt, primeSteel!60, dash pattern=on 2.5mm off 1.5pt}
]
\node[fill=none, draw=primeSteel!45, line width=0.6pt, rounded corners=3pt,
  minimum width=85mm, minimum height=30mm] (diffbox) at (43,42) {};
\node[anchor=west, font=\scriptsize\bfseries, text=black] at (2,55.6)
  {diffusion loop};
\node[band, minimum width=66mm, minimum height=28mm] (gband) at (52.5,42) {};
\node[anchor=west, font=\scriptsize\bfseries, text=black] at (21,52.7)
  {Generator\; $G_\theta$};
\node[iobox, minimum width=17mm, text width=15mm] (g0) at (9.5,40)
  {IMU obs.\\$[\boldsymbol{O};\boldsymbol{Y}_t]$\\$\mathbb{R}^{12{\times}100}$};
\node[fill=primeSteel!6, draw=primeSteel, line width=0.6pt, rounded corners=1pt,
  minimum width=11mm, text width=9mm, minimum height=11mm,
  font=\scriptsize] (g1) at (26,40)
  {Conv1d\\$+$GN};
\node[denbox, minimum width=34mm, minimum height=22mm] (den) at (51,40) {};
\node[anchor=west, font=\scriptsize\bfseries, text=black] at (35.5,49.4)
  {Mamba-2 U-Net};
\node[mblk, minimum width=9mm] (uDown) at (39,42){Down};
\node[mblk, minimum width=11mm] (uMid) at (50.5,42){Mid+SA};
\node[mblk, minimum width=8mm] (uUp) at (61.5,42){Up};
\draw[plain] (uDown.east) -- (uMid.west);
\draw[plain] (uMid.east) -- (uUp.west);
\draw[cond] (39,45.2) .. controls (50.5,47.4) .. (61.5,45.2);
\node[black, font=\fontsize{6}{7}\selectfont\itshape,
  fill=white, inner sep=0.6pt] at (50.5,47.3){skip};
\node[tnode, minimum width=16mm] (tg) at (50,31.8){$t{\to}$AdaLN-Z};
\draw[cond] (46,33.5) -- (39,39);
\draw[cond] (50,33.5) -- (50.5,39);
\draw[cond] (54,33.5) -- (61.5,39);
\node[iobox, minimum width=14mm, text width=12mm] (g5) at (77.5,40)
  {Conv head\\$\hat{\boldsymbol{Y}}_0$\\$\mathbb{R}^{6{\times}100}$};
\draw[data] (g0.east) -- (g1.west);
\draw[data] (g1.east) -- (den.west);
\draw[data] (den.east) -- (g5.west);
\draw[data] (g5.north) -- (77.5,54.5) -- (9.5,54.5) -- (g0.north);
\draw[dashsep] (0.5,26) -- (85.5,26);
\node[font=\fontsize{6}{7}\selectfont\itshape, text=black, anchor=east] at (85,27.9){deployed};
\node[lbox, inner xsep=1pt, anchor=west] (lrec) at (24.6,22)
  {$\mathcal{L}_{\text{multi-goal}}$};
\node[lbox, inner xsep=1pt, right=2.5mm of lrec] (lg)
  {$\mathcal{L}_G$ total};
\node[lbox, inner xsep=1pt, right=2.5mm of lg] (ladv)
  {$\ell_{\mathrm{adv}}$};
\node[lbox, inner xsep=1pt, right=2.5mm of ladv] (ld)
  {$\mathcal{L}_D$};
\draw[data] (ladv.west) -- (lg.east);
\draw[data] (lrec.east) -- (lg.west);
\coordinate (stripB) at (0,18.5);
\coordinate (stripT) at (0,25.5);
\coordinate (divm) at ($(ladv.east)!0.5!(ld.west)$);
\draw[line width=0.6pt, primeSteel!60, dash pattern=on 0.4mm off 1.4mm, line cap=round] (divm |- stripB) -- (divm |- stripT);
\draw[cond] (lg.north) -- ++(0,3.5);
\draw[data] (ld.south) -- ++(0,-1);
\node[band, minimum width=83mm, minimum height=15mm] (dband) at (42,10) {};
\node[anchor=west, font=\scriptsize\bfseries, text=black] at (14,15.4)
  {Critic\; $D_\varphi$};
\node[cbox, minimum width=11mm, text width=9mm] (d0) at (7.5,10)
  {split\\$[\boldsymbol{O};\hat{\boldsymbol{Y}}_0]$};
\node[cbox, minimum width=12mm, text width=10mm] (d1) at (21.5,10)
  {SN-Conv};
\node[cbox, minimum width=8mm, text width=6.5mm] (d2) at (34,10)
  {X-attn};
\node[cbox, minimum width=13mm, text width=11.5mm] (d3) at (47,10)
  {SN-ResBlk};
\node[cbox, minimum width=13mm, text width=11mm] (d4a) at (62.5,10)
  {Pool+MLP};
\node[fill=primeSteel, text=white, rounded corners=1pt, line width=0.5pt,
  draw=primeSteel, font=\fontsize{6}{7}\selectfont, minimum width=8mm,
  text width=6mm, minimum height=8mm] (d4b) at (75.5,10)
  {logit};
\draw[data] (d0.east) -- (d1.west);
\draw[data] (d1.east) -- (d2.west);
\draw[data] (d2.east) -- (d3.west);
\draw[data] (d3.east) -- (d4a.west);
\draw[data] (d4a.east) -- (d4b.west);
\draw[data] (g0.south) -- (9.5,14);
\draw[data] (g5.south) -- (77.5,31) -- (69.2,31) -- (69.2,17) -- (5,17) -- (5,14);
\node[primeNavy, font=\fontsize{6}{7}\selectfont, anchor=west] (y0lbl) at (69.4,22.4) {$\hat{\boldsymbol{Y}}_0$};
\node[primeNavy, font=\scriptsize, anchor=east] at (9.0,24){$\boldsymbol{O}$};
\draw[data] (d4b.north) -- ++(0,2.2) -| (ladv.south);
\node[font=\fontsize{6}{7}\selectfont\itshape, text=black, anchor=east,
  fill=none, inner sep=1pt] (trainonly) at (85,24.1){training-only};
\end{tikzpicture}
\caption{\textbf{Architecture:} $G_\theta$ forecasts $\hat{\boldsymbol{Y}}_0$ from $(\mathbf{O},\mathbf{Y}_t)$ in one pass; $\mathcal{L}_G$ trains $G$ while $\mathcal{L}_D$ trains the train-only critic $D_\varphi$ (dashed blue $=$ $t$-conditioning and skip; dashed gray $=$ deployed/training-only split).}
\label{fig:architecture}
\vspace*{-1pt}
\end{figure}
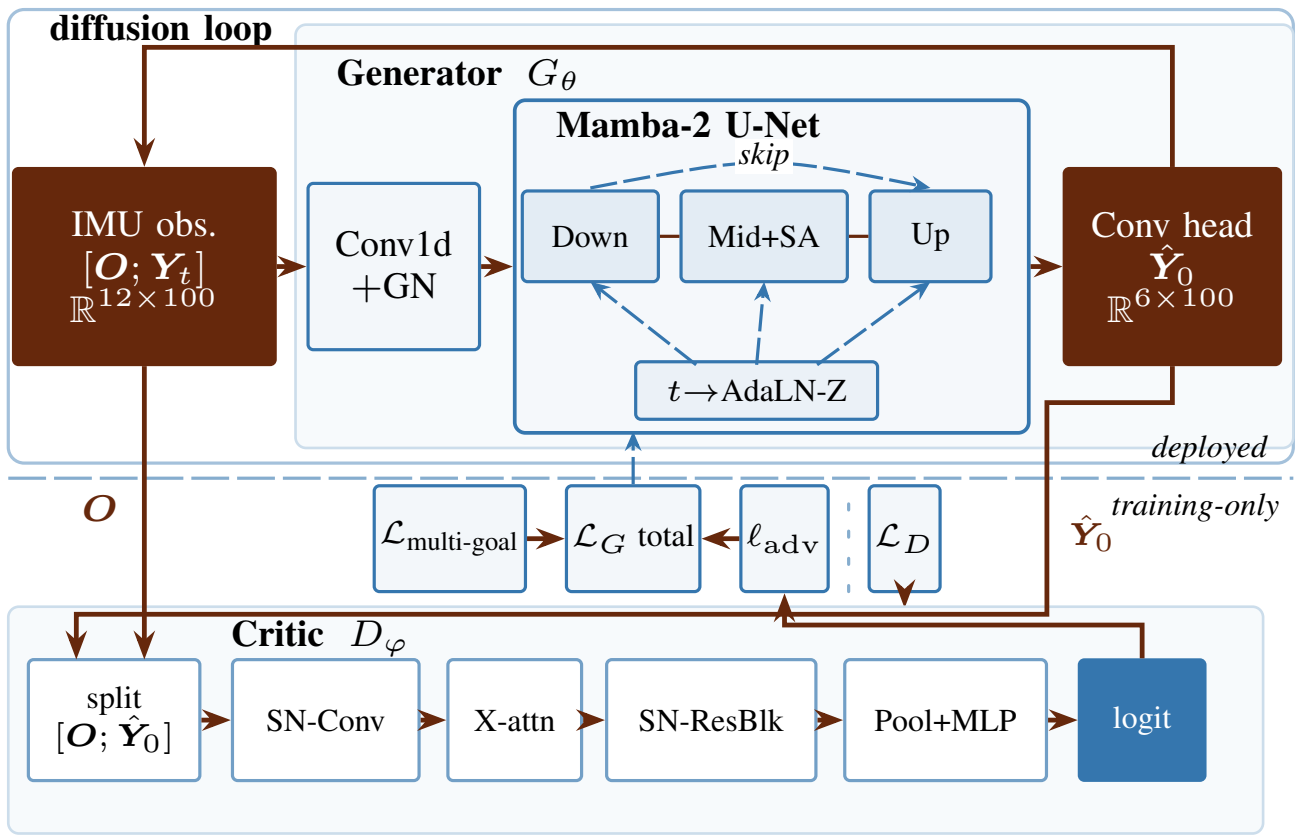

\paragraph{Model Architecture}
PRIME operates directly on time-domain sequences with a fixed dense interface: let the observed IMU window be $\mathbf{O}\in\mathbb{R}^{6\times100}$ and the noisy output candidate be $\mathbf{Y}_{t}\in\mathbb{R}^{6\times100}$. The denoiser receives $[\mathbf{O};\mathbf{Y}_{t}]\in\mathbb{R}^{12\times100}$ and predicts $\hat{\mathbf{Y}}_{0}\in\mathbb{R}^{6\times100}$ with horizon $H{=}100$ in one pass. This matches the dense shape of CTIN/DiffusionIMU ($\mathbb{R}^{3\times100}$) and the adapted RoNIN-LSTM/TCN variants, with additional angular velocity channels. RoNIN Seen/Unseen and Hybrid evaluations share this architecture. The generator comprises a time-domain Mamba-2 U-Net denoiser $G_\theta$, built from Mamba-2 Selective State-Space Models (SSMs)~\cite{dao2024mamba2}, and a train-only channel-split discriminator $D_\varphi$; the total loss is denoted in \autoref{eq:total_loss}, while \autoref{fig:architecture} annotates all block dimensions and the code release lists the remaining architectural details.

\paragraph{Noisy-Sequence Training and Inference}
PRIME uses the DPM-Solver++ scheduler~\cite{lu2022dpm} under the \textit{sample}-prediction formulation, in which the network directly estimates the clean velocity sequence $\hat{\mathbf{Y}}_0$. During training, the scheduler supplies noise levels for denoising regularization. The main single-evaluation configuration reduces to a first-order endpoint update (\autoref{subsec:inference_step}); the schedule configuration is \num{1000} steps of a cosine noise schedule with $\beta$ from \num{1e-7} to \num{2e-2}.

\subsection{Multi-Goal Loss Function}
Let $\mathbf{Y}_m=[\mathbf{y}_{m,1},\ldots,\mathbf{y}_{m,H}]$ and $\hat{\mathbf{Y}}_m$ denote the ground-truth and predicted sequences for $m\in\{\vec{v},\vec{\omega}\}$ over horizon $H=100$. At scheduler index $t$, the model receives $\mathbf{Y}_{m,t}=\alpha_t\mathbf{Y}_m+\sigma_t\boldsymbol{\epsilon}$, with $\alpha_t,\sigma_t$ the forward-diffusion coefficients, and directly predicts $\hat{\mathbf{Y}}_m$. For $\mathcal{K}=\{\mathrm{point},\mathrm{end},\mathrm{CS},\mathrm{SSIM}\}$, the generator objective uses homoscedastic uncertainty weighting~\cite{kendall2018multi} with clipped signal-to-noise-ratio (SNR) weighting:
\begin{equation}
  \begin{aligned}
    \mathcal{L}_{G}                 & =\mathcal{L}_{\text{multi-goal}}
    +e^{-s_{\mathrm{adv}}}\mathbb E_b[\rho(t_b)\ell_{\mathrm{adv},b}]
    +s_{\mathrm{adv}},                                                           \\
    \mathcal{L}_{\text{multi-goal}} & =
    \sum_m\sum_{k\in\mathcal K}\left[e^{-s_{m,k}}
    \mathbb E_b[\rho(t_b)\ell_{k,b}^{m}]+s_{m,k}\right],                         \\
    \rho(t)
                                    & =\frac{\min(\operatorname{SNR}(t),\gamma)}
    {\operatorname{SNR}(t)},                                                     \\
    \operatorname{SNR}(t)           & =\frac{\alpha_t^2}{\sigma_t^2}.
  \end{aligned}
  \label{eq:total_loss}
\end{equation}
Here $b$ indexes a mini-batch, $\gamma=5$, and each $s=\log\sigma^{2}$ is a learned uncertainty weight (distinct from $\sigma_t$); the additive $s$ prevents trivial uncertainty growth, and $\rho(t)$ limits low-noise influence.

\paragraph{Pointwise and endpoint motion losses}
With sampling interval $\Delta t=$ \qty{0.01}{\second}, linear velocity uses a scaled mean-squared residual. Angular-rate error maps each sample to $SO(3)$, see \autoref{eq:point_rotation}, where $\operatorname{Exp}$ and $\operatorname{Log}$~\cite{wang2023pypose} map between $\mathfrak{so}(3)$ and $SO(3)$ via $(\cdot)^\wedge$ and $(\cdot)^\vee$:
\begin{equation}
  \ell_{\mathrm{point}}^{\vec{\omega}}
  =\frac{1}{H}\sum_{i=1}^{H}
  \left\|\operatorname{Log}\!\left(
  \operatorname{Exp}(-\Delta t\hat{\vec{\omega}}_i^\wedge)
  \operatorname{Exp}(\Delta t\vec{\omega}_i^\wedge)
  \right)^\vee\right\|_2.
  \label{eq:point_rotation}
\end{equation}
The endpoint terms are first-order regularizers against net drift over the forecast window, see \autoref{eq:endpoint_losses}; the summed-exponential form approximates sequential composition $\prod_i\operatorname{Exp}(\Delta t\vec{\omega}_i)$, exact only when rotations commute:
\begin{align}
  \ell_{\mathrm{end}}^{\vec{v}}
                    & =\left\|\Delta t\sum_{i=1}^{H}
  (\hat{\vec{v}}_i-\vec{v}_i)\right\|_2,                 \\
  \boldsymbol\theta & =\Delta t\sum_i\vec{\omega}_i,
  \quad\hat{\boldsymbol\theta}=\Delta t\sum_i\hat{\vec{\omega}}_i,
  \nonumber                                              \\
  \ell_{\mathrm{end}}^{\vec{\omega}}
                    & =\left\|\operatorname{Log}\!\left[
    \operatorname{Exp}(-\hat{\boldsymbol\theta}^{\wedge})
    \operatorname{Exp}(\boldsymbol\theta^{\wedge})\right]^{\vee}\right\|_2.
  \label{eq:endpoint_losses}
\end{align}
\paragraph{Temporal-shape losses}
A cosine term preserves per-sample vector direction and a joint-channel \num{1}D SSIM term with an \num{11}-sample Gaussian kernel preserves local temporal structure, applied to velocity vectors and their $SO(3)$ logarithmic counterparts.

\paragraph{Adversarial loss}
The discriminator jointly conditions on the observed IMU window $\mathbf O$ and either the real or generated six-channel forecast, trained with the BCE-with-logits loss. This term penalizes locally implausible temporal patterns that pointwise reconstruction alone may smooth.

\section{Evaluation}
\label{sec:evaluation}
\subsection{Experimental Protocol}
The evaluation protocol is standardized across two configurations using a fixed \qty{1}{\second} observation window sampled at \qty{100}{\hertz}: the RoNIN Seen/Unseen datasets and a diverse Hybrid dataset. The RoNIN setting uses a RoNIN-only checkpoint for \autoref{tab:ronin_comprehensive} and the Hybrid setting a jointly trained checkpoint for \autoref{tab:hybrid_comparison}. For Hybrid, one model is jointly trained with shared weights on quadruped GrandTour~\cite{frey_tuna2026grandtour} data together with pedestrian RoNIN Seen~\cite{9196860} and TLIO~\cite{liu2020tlio} data. The Hybrid test set contains \num{6}, \num{32}, \num{32}, and \num{36} trajectories from GrandTour, RoNIN Seen, RoNIN Unseen, and TLIO, respectively. All experiments use \num{100}-sample input and target windows with stride \num{33} during training and stride \num{100} during evaluation. Each prediction is paired with the immediately subsequent ground-truth window at original timestamps. Ground-truth precision varies by subset---ARCore~\cite{GoogleARCore}, the Multi-State Constraint Kalman Filter (MSCKF)~\cite{mourikis2007multi}, and Leica Nova MS60 Total Stations~\cite{LeicaNovaMS60}---with ARCore occasionally drifting at centimeter level and rotationally beyond \qty{20}{\degree}. Training in our forecasting harness uses AdamW (\num{1e-4}, batch \num{128}) for $\approx$ \qty{10}{\hour} on Hybrid and $\approx$ \qty{4.5}{\hour} on RoNIN Seen, with seed \num{42}. The reported $\pm$ values are cross-trajectory standard deviations. All forecasting comparisons use the same timestamp alignment, data splits, windowing, and training harness so that differences are measured under a controlled protocol. GrandTour uses the robot onboard IMU with native sampling of $\approx$ \qty{200}{\hertz}, resampled to \qty{100}{\hertz}, with the guideline split; RoNIN Seen and TLIO contribute pedestrian windows with window \num{100}, stride \num{33}, and next-window targets.

\paragraph{Baseline Implementations}
For DiffusionIMU, CTIN, and iMoT, no implementation directly executable under our common subsequent-window forecasting harness was available at the time of submission, so we re-implemented them following their published architectures and objectives. Importantly, we do not treat their forecasting-adapted results as reproductions of the original estimation task: Table~\ref{tab:ronin_comprehensive} separates three quantities: \emph{Pub.}, the result reported by the original authors; \emph{Rep.}, our implementation evaluated on the original observed-window target; and \emph{Fore.}, the same implementation retrained for the immediately subsequent window. Consequently, the Rep.--Fore.\ change measures the effect of converting a given architecture from estimation to forecasting within our harness, whereas PRIME-vs.-``-F'' comparisons evaluate all models on the same forecasting target; these adapted baselines are reference points for a task the original methods were not designed for, not their maximum achievable performance. For TLIO, our \qty{100}{\hertz} harness evaluates only the learned estimator without the original EKF stage, hence TLIO-Net(-F) rather than the complete TLIO system. Our estimator-only TLIO-Net-F matches the positioning accuracy reported in the original paper on the TLIO datasets (\autoref{tab:hybrid_comparison}: ATE \qty{2.07}{\meter})~\cite{liu2020tlio}, indicating that the EKF stage provides only marginal improvement in this setting. Further, the TLIO EKF stage requires the raw IMU stream at \qty{1000}{\hertz} to perform its propagation, which most datasets do not provide. We therefore report TLIO-Net(-F) results only, which are sufficient to establish the relative performance of the learned estimator under our common forecasting.

\subsection{Evaluation Metrics}
We adopt Absolute Trajectory Error (ATE) and Relative Trajectory Error (RTE)~\cite{sturm2012benchmark}, consistent with recent inertial-odometry literature~\cite{9196860,Chen_Lu_Markham_Trigoni_2018,liu2020tlio,teng2025diffusionimu,rao2022ctin}. Predicted linear-velocity sequences are integrated with $\Delta t=$ \qty{0.01}{\second} and consecutive non-overlapping \qty{1}{\second} forecast windows are concatenated in timestamp order into one predicted trajectory per test sequence; no filtering or correction is applied after prediction. ATE demonstrates the complete predicted trajectory to its reference with one rigid rotation-and-translation transform, with no scale fitting, while RTE measures relative-motion error over \qty{60}{\second} segments of the same stitched trajectory. Denoting the aligned predicted positions by $\hat{\mathbf{p}}_i$ and the reference positions by $\mathbf{p}_i$, the two metrics take the RMSE forms in \autoref{eq:ate} and \autoref{eq:rte}, where $k$ indexes the $M$ relative-motion segments with start and end indices $s_k$ and $e_k$:

\begin{align}
  \mathrm{ATE} & =\sqrt{\frac{1}{N}\sum_{i=1}^{N}\|\hat{\mathbf{p}}_i-\mathbf{p}_i\|_2^2},
  \label{eq:ate}                                                                                                                               \\
  \mathrm{RTE} & =\sqrt{\frac{1}{M}\sum_{k=1}^{M}\|(\hat{\mathbf{p}}_{e_k}-\hat{\mathbf{p}}_{s_k})-(\mathbf{p}_{e_k}-\mathbf{p}_{s_k})\|_2^2}.
  \label{eq:rte}
\end{align}
Metrics are computed per test trajectory; the tables report cross-trajectory mean and standard deviation. Our quantitative claims concern translational forecasting; the angular-rate channel is auxiliary and is discussed separately in \autoref{sec:discussion}.

\subsection{Performance Benchmark on the RoNIN Datasets}
\begin{table*}[t]
    \centering
    \vspace*{5pt}
    \begin{threeparttable}
        \caption{\textbf{RoNIN performance:} reports published, replicated, and forecasting-adapted errors with retrospective classical references.}
        \label{tab:ronin_comprehensive}
        \footnotesize
        \renewcommand{\arraystretch}{0.92}
        \setlength{\tabcolsep}{1.0pt}
        \begin{tabular*}{\textwidth}{@{}l @{\extracolsep{\fill}} cc ccc ccc cc@{}}
            \toprule
            \textbf{Method} & \textbf{Output} & \textbf{Params} & \multicolumn{3}{c}{\textbf{Seen ATE}} & \multicolumn{3}{c}{\textbf{Unseen ATE}} & \multicolumn{2}{c}{\textbf{Forecasting diff.}} \\
            \cmidrule(lr){4-6} \cmidrule(lr){7-9} \cmidrule(lr){10-11}
                            & \textit{native} & \textit{M} & Pub. & Rep. & Fore. & Pub. & Rep. & Fore. & (\%) & (\%) \\
            \midrule
            Naive Integration
                            & N/A & N/A
                            & N/A                                    & $467.60\pm668.64$                     & N/A
                            & N/A                                    & $450.77\pm467.09$                     & N/A
                            & N/A                                   & N/A                                     \\
            PDR
                            & N/A & N/A
                            & N/A                                    & $26.04\pm13.16$                       & N/A
                            & N/A                                    & $23.49\pm10.35$                       & N/A
                            & N/A                                   & N/A                                     \\
            IONet (AAAI'18)~\cite{Chen_Lu_Markham_Trigoni_2018}
                            & $(\vec{v},\omega) \in \mathbb{R}^{7\times1}$ & 1.16
                            & N/A                                    & $4.83\pm1.90$                         & $6.20\pm2.71$
                            & N/A                               & $5.54\pm3.44$                         & $6.35\pm3.89$
                            & $-28.4\%$                             & $-14.6\%$                               \\
            TLIO-Net (RA-L'20)~\cite{liu2020tlio}
                            & $(\vec{v},\sigma) \in \mathbb{R}^{6\times1}$ & 5.03
                            & N/A                                    & $3.95\pm1.67$                         & $4.37\pm1.81$
                            & N/A                                    & $5.06\pm3.48$                         & $5.89\pm3.36$
                            & $-10.6\%$                             & $-16.4\%$                               \\
            RoNIN (ICRA'20)~\cite{9196860}
                            & $\vec{v} \in \mathbb{R}^{3\times1}$ & 15.57
                            & $3.54$                                & $4.66\pm2.55$                         & $5.00\pm2.11$
                            & $5.14$                                & $5.95\pm3.49$                         & $6.78\pm3.53$
                            & $-7.3\%$                              & $-13.9\%$                               \\
            RoNIN-LSTM (ICRA'20)~\cite{9196860}
                            & $\vec{v} \in \mathbb{R}^{3\times100}$ & 0.21
                            & $4.18$                                & $4.12\pm1.87$                         & $4.48\pm1.79$
                            & $5.32$                                & $5.98\pm3.55$                         & $6.20\pm3.88$
                            & $-8.7\%$                              & $-3.7\%$                                \\
            RoNIN-TCN (ICRA'20)~\cite{9196860}
                            & $\vec{v} \in \mathbb{R}^{3\times100}$ & 0.14
                            & $4.38$                                & $5.08\pm2.32$                         & $6.21\pm2.81$
                            & $5.70$                                & $5.97\pm3.33$                         & $8.44\pm5.66$
                            & $-22.1\%$                             & $-41.5\%$                               \\
            CTIN (AAAI'22)~\cite{rao2022ctin}
                            & $(\vec{v},\sigma) \in \mathbb{R}^{3\times100}$ & 0.70
                            & $4.62$                                & $4.79\pm1.81$                         & $5.43\pm2.51$
                            & $5.61$                                & $6.22\pm3.38$                         & $6.48\pm3.06$
                            & $-13.4\%$                             & $-4.3\%$                                \\
            DiffusionIMU (IJCAI'25)~\cite{teng2025diffusionimu}
                            & $(\vec{v},\sigma) \in \mathbb{R}^{3\times100}$ & 1.86
                            & $3.64$                                & $3.81\pm1.70$                         & $4.83\pm1.77$
                            & $5.27$                                & $5.28\pm3.06$                         & $5.60\pm1.83$
                            & $-26.8\%$                             & $-6.2\%$                                \\
            iMoT (AAAI'25)~\cite{nguyen2025imot}
                            & $\vec{v} \in \mathbb{R}^{3\times1}$ & 1.32
                            & $3.78$                                & $4.52\pm1.95$                         & $5.25\pm1.99$
                            & $5.31$                                & $5.89\pm3.00$                         & $6.80\pm4.34$
                            & $-16.2\%$                             & $-15.5\%$                               \\
            EqNIO (ICLR'25)~\cite{jayanth2025eqnio}
                            & $\vec{v} \in \mathbb{R}^{3\times1}$ & 5.03
                            & $3.32$                                & $3.38\pm1.46$                         & $\mathbf{3.78\pm1.50}$
                            & $4.42$                                & $4.34\pm2.28$                         & $5.17\pm2.58$
                            & $-11.7\%$                             & $-18.9\%$                               \\
            \midrule
            \multicolumn{11}{l}{\textit{Ablation study}} \\
            PRIME w/o Adv.
                            & $(\vec{v},\vec{\omega}) \in \mathbb{R}^{6\times100}$ & 2.68$^{\S}$
                            & N/A                                   & N/A                                     & $6.77\pm3.47$
                            & N/A                                   & N/A                                     & $7.54\pm5.67$
                            & N/A                                   & N/A                                     \\
            PRIME w/o Diff.
                            & $(\vec{v},\vec{\omega}) \in \mathbb{R}^{6\times100}$ & 2.68$^{\S}$
                            & N/A                                   & N/A                                     & $4.92\pm2.26$
                            & N/A                                   & N/A                                     & $5.68\pm3.17$
                            & N/A                                   & N/A                                     \\
            \textbf{PRIME}
                            & $(\vec{v},\vec{\omega}) \in \mathbb{R}^{6\times100}$ & 2.68$^{\ddagger}$
                            & N/A                                   & N/A                                     & $3.84\pm1.52$
                            & N/A                                   & N/A                                     & $\mathbf{4.88\pm2.50}$
                            & N/A                                   & N/A                                     \\
            \bottomrule
        \end{tabular*}
        \begin{tablenotes}
            \footnotesize
            \item[] $^{\ddagger\S}$Forecaster params ($+$98.1\,K train-only discriminator excluded from inference); ablations share the forecaster. PDR/Naive rows are retrospective classical references (RoNIN protocol, fixed 0.67\,m PDR stride), not forecasting-adapted. TLIO-Net denotes the learned TLIO estimator evaluated without its EKF filtering stage and should not be interpreted as the complete TLIO system.
        \end{tablenotes}
    \vspace*{-5pt}
    \end{threeparttable}
\end{table*}
For each architecture, the forecasting-adapted ``-F'' counterpart is trained to predict the same timestamp-aligned subsequent \qty{1}{\second} target used by PRIME; these comparisons therefore evaluate forecasting performance under a common target, rather than claiming equivalence to each method's native estimation setting. In \autoref{tab:ronin_comprehensive}, with ATE in meters as Mean$\pm$SD, Pub.\ is the ATE mean reported in the original paper, Rep.\ is our replication, and Fore.\ is our forecasting adaptation using \num{1} pass for \num{100} frames; Forecasting diff.\ divides Rep.\ minus Fore.\ by Rep. The Pub.-Rep.\ gap reflects replication: CTIN, DiffusionIMU, and iMoT are re-implemented without official code, and other baselines use stride \num{33} instead of \num{10}, while the Rep.-Fore.\ gap measures next-window forecasting ability under the same harness. Across all nine adapted architectures and both splits, each of the \num{18} Rep.-to-Fore. comparisons increases the reported ATE mean, with a median penalty of \qty{14.3}{\percent} ranging from \qty{3.7}{\percent} to \qty{41.5}{\percent}. This consistent degradation shows descriptively that predicting the subsequent window is materially harder than reconstructing an observed window in the same harness, rather than a trivial timestamp shift. PRIME obtains Seen ATE of \qty{3.84}{\meter}, within \qty{0.06}{\meter} of EqNIO-F at \qty{3.78}{\meter}, and the lowest Unseen ATE of \qty{4.88}{\meter}. Its reported mean is \qty{23}{\percent} lower than RoNIN-F on Seen, from \qty{5.00}{\meter} to \qty{3.84}{\meter}, and \qty{5.6}{\percent} lower than EqNIO-F on Unseen, from \qty{5.17}{\meter} to \qty{4.88}{\meter}. RoNIN-LSTM-F and RoNIN-TCN-F provide deliberately lightweight dense temporal references under the same future-window target; PRIME's gains over these recurrent and convolutional predictors show that the result is not explained by simply shifting a generic sequence model to the next window. Projected onto the East-North plane per RoNIN/TLIO convention, positional results exclude barometer-less vertical drift.

\subsection{Performance Benchmark on Hybrid Datasets}
\begin{table*}[t]
    \centering
    \vspace*{5pt}
    \begin{threeparttable}
\caption{\textbf{Hybrid performance:} evaluates our forecasting adaptations using one shared checkpoint across GrandTour, RoNIN (seen/unseen), and TLIO; CTIN, DiffIMU, and iMoT use our reimplementations. TLIO-Net-F denotes the learned TLIO estimator evaluated without its EKF stage.}
        \label{tab:hybrid_comparison}
    \footnotesize
    \setlength{\tabcolsep}{0.8pt}
        \renewcommand{\arraystretch}{0.95}
        \begin{tabular*}{\textwidth}{@{}l @{
            \extracolsep{\fill}} ccccccccc|c@{}}
            \toprule
            \textbf{ATE (m)}
            & \textbf{IONet-F$^{\dagger}$} & \textbf{TLIO-Net-F$^{\dagger}$} & \textbf{R-ResNet-F$^{\dagger}$} & \textbf{R-LSTM-F} & \textbf{R-TCN-F}
            & \textbf{CTIN-F} & \textbf{DiffIMU-F} & \textbf{iMoT-F$^{\dagger}$} & \textbf{EqNIO-F$^{\dagger}$} & \textbf{PRIME} \\
            \midrule
            GrandTour
            & $4.02 \pm 3.49$ & $4.89 \pm 2.86$ & $3.91 \pm 3.05$ & $2.95 \pm 1.64$ & $4.43 \pm 3.01$
            & $2.25 \pm 0.90$ & $4.42 \pm 3.21$ & $3.67 \pm 2.61$ & $3.61 \pm 3.63$ & $\mathbf{2.15 \pm 1.21}$ \\
            RoNIN Seen
            & $5.47 \pm 2.38$ & $6.12 \pm 2.03$ & $4.77 \pm 1.91$ & $4.93 \pm 1.92$ & $5.32 \pm 2.38$
            & $4.80 \pm 1.98$ & $6.72 \pm 2.62$ & $5.23 \pm 1.86$ & $\mathbf{4.04 \pm 1.47}$ & $4.12 \pm 1.77$ \\
            RoNIN Unseen
            & $6.80 \pm 3.76$ & $6.81 \pm 2.97$ & $6.82 \pm 5.14$ & $6.29 \pm 3.51$ & $6.81 \pm 3.43$
            & $6.16 \pm 3.93$ & $7.63 \pm 3.18$ & $6.14 \pm 3.69$ & $\mathbf{5.05 \pm 2.76}$ & $5.73 \pm 3.20$ \\
            TLIO
            & $2.17 \pm 1.45$ & $2.07 \pm 1.48$ & $1.88 \pm 1.32$ & $1.92 \pm 1.26$ & $2.01 \pm 1.36$
            & $\mathbf{1.61 \pm 1.22}$ & $2.30 \pm 1.49$ & $2.02 \pm 1.27$ & $1.73 \pm 1.34$ & $1.79 \pm 1.32$ \\
            Average
            & $4.67 \pm 3.33$ & $4.88 \pm 3.07$ & $4.36 \pm 3.77$ & $4.21 \pm 2.97$ & $4.60 \pm 3.21$
            & $3.98 \pm 3.18$ & $5.36 \pm 3.44$ & $4.33 \pm 3.03$ & $\mathbf{3.53 \pm 2.49}$ & $3.70 \pm 2.72$ \\
            \bottomrule
        \end{tabular*}

        \vspace{2pt}
        \begin{tabular*}{\textwidth}{@{}l @{
            \extracolsep{\fill}} ccccccccc|c@{}}
            \toprule
            \textbf{RTE (m)}
            & \textbf{IONet-F$^{\dagger}$} & \textbf{TLIO-Net-F$^{\dagger}$} & \textbf{R-ResNet-F$^{\dagger}$} & \textbf{R-LSTM-F} & \textbf{R-TCN-F}
            & \textbf{CTIN-F} & \textbf{DiffIMU-F} & \textbf{iMoT-F$^{\dagger}$} & \textbf{EqNIO-F$^{\dagger}$} & \textbf{PRIME} \\
            \midrule
            GrandTour
            & $1.57 \pm 0.71$ & $1.67 \pm 0.69$ & $1.61 \pm 0.65$ & $1.20 \pm 0.37$ & $1.58 \pm 0.59$
            & $0.89 \pm 0.24$ & $1.71 \pm 0.53$ & $1.42 \pm 0.55$ & $1.61 \pm 0.71$ & $\mathbf{0.76 \pm 0.22}$ \\
            RoNIN Seen
            & $3.02 \pm 1.34$ & $3.22 \pm 1.27$ & $2.90 \pm 1.25$ & $3.02 \pm 1.39$ & $3.11 \pm 1.40$
            & $3.01 \pm 1.45$ & $3.44 \pm 1.27$ & $3.01 \pm 1.33$ & $2.90 \pm 1.34$ & $\mathbf{2.62 \pm 1.32}$ \\
            RoNIN Unseen
            & $4.26 \pm 1.88$ & $4.58 \pm 2.10$ & $4.16 \pm 1.83$ & $4.51 \pm 2.07$ & $4.60 \pm 2.15$
            & $4.41 \pm 2.09$ & $4.77 \pm 2.01$ & $4.14 \pm 1.71$ & $4.22 \pm 2.07$ & $\mathbf{4.08 \pm 1.79}$ \\
            TLIO
            & $1.55 \pm 1.96$ & $1.56 \pm 1.99$ & $1.48 \pm 2.00$ & $1.49 \pm 2.01$ & $1.51 \pm 1.95$
            & $1.34 \pm 1.95$ & $1.76 \pm 2.07$ & $1.52 \pm 1.94$ & $1.43 \pm 1.91$ & $\mathbf{1.31 \pm 1.95}$ \\
            Average
            & $2.81 \pm 2.05$ & $2.98 \pm 2.18$ & $2.73 \pm 2.02$ & $2.85 \pm 2.21$ & $2.93 \pm 2.22$
            & $2.75 \pm 2.23$ & $3.17 \pm 2.18$ & $2.75 \pm 1.98$ & $2.72 \pm 2.10$ & $\mathbf{2.51 \pm 2.05}$ \\
            \bottomrule
        \end{tabular*}
        \begin{tablenotes}
            \footnotesize
            \item[] $^{\dagger}$Sparse method: single-point displacement per forward pass.
        \end{tablenotes}
    \vspace*{-5pt}
    \end{threeparttable}
\end{table*}
\autoref{tab:hybrid_comparison} evaluates forecasting-adapted methods using one jointly trained checkpoint across GrandTour, RoNIN Seen/Unseen, and TLIO. The trajectory-weighted average over all \num{106} test trajectories gives PRIME a lower mean positional RTE than EqNIO-F (\qty{2.51}{\meter} vs.\ \qty{2.72}{\meter}) and a higher mean ATE (\qty{3.70}{\meter} vs.\ \qty{3.53}{\meter}). Because this aggregate contains \num{100} pedestrian trajectories but only \num{6} GrandTour quadruped trajectories, we also compute dataset-macro averages that weight the four evaluation regimes equally. Under this balanced view, PRIME improves both RTE (\qty{2.19}{\meter} vs.\ \qty{2.54}{\meter}) and ATE (\qty{3.45}{\meter} vs.\ \qty{3.61}{\meter}) over EqNIO-F. Dataset-wise, PRIME achieves the lowest mean RTE on all four regimes and the lowest GrandTour ATE; CTIN-F leads TLIO ATE, while EqNIO-F leads Seen and Unseen ATE. Across the eight block--metric comparisons, PRIME is the only method whose reported mean ranks within the top three in every case: first in five, second in two, and third in one. Reporting trajectory-weighted, dataset-macro, and blockwise results together therefore identifies consistent cross-regime ranking while preventing the pedestrian subsets from overfitting.

\subsection{Offline Robotic-Dataset Evaluation: GrandTour}
We evaluate PRIME offline on the real-world robotic GrandTour dataset~\cite{frey_tuna2026grandtour} using the shared Hybrid checkpoint. Among the forecasting adaptations, PRIME obtains the lowest positional RTE at \qty{0.76}{\meter} and the lowest positional ATE at \qty{2.15}{\meter}, ahead of CTIN-F (\qty{0.89}{\meter}/\qty{2.25}{\meter}). GrandTour thus shows that the shared checkpoint is strongest on quadruped motion, while results on the pedestrian datasets remain domain-dependent.

\subsection{Ablation Study: Adversarial Objective}
Ablating the discriminator (PRIME w/o Adv.\ in \autoref{tab:ronin_comprehensive}) increases Seen ATE from \qty{3.84}{\meter} to \qty{6.77}{\meter} and Unseen ATE from \qty{4.88}{\meter} to \qty{7.54}{\meter}. This variant retains the same forecaster architecture, diffusion-schedule noisy-input training, and multi-goal objective with single-step inference ($K_{\mathrm{inf}}{=}1$), removing only the conditional discriminator and its adversarial term, so the degradation isolates the adversarial contribution. This result is consistent with the discriminator acting as a temporal regularizer beyond the SSIM shape term, penalizing locally implausible velocity profiles that pointwise reconstruction alone smooths over.

\subsection{Ablation Study: Inference Step \& Diffusion}
\label{subsec:inference_step}
\begin{table}[t]
  \centering
  \caption{\textbf{Inference steps:} accuracy saturates at one step while cost scales linearly.}
  \label{tab:diffusion_steps_tradeoff}
  \footnotesize
  \setlength{\tabcolsep}{1.5pt}
  \renewcommand{\arraystretch}{0.92}
  \begin{tabular*}{\columnwidth}{@{}l @{
      \extracolsep{\fill}} ccccc@{}}
    \toprule
    \multirow{2}{*}{\textbf{Metric}}
    & \multicolumn{5}{c}{\textbf{Number of inference steps} $K_{\mathrm{inf}}$} \\
    \cmidrule(l){2-6}
    & \textbf{1} & 2 & 5 & 10 & 20 \\
    \midrule
    Seen ATE (m)   & \textbf{3.84} & 3.85 & 3.86 & 3.86 & 3.86 \\
    Seen RTE (m)   & \textbf{2.52} & 2.53 & 2.53 & 2.54 & 2.54 \\
    Unseen ATE (m) & \textbf{4.88} & 4.88 & 4.88 & 4.88 & 4.88 \\
    Unseen RTE (m) & \textbf{3.91} & 3.92 & 3.92 & 3.92 & 3.92 \\
    \midrule
    FLOPs           & \textbf{1.28G} & 2.55G & 6.39G & 12.77G & 25.55G \\
    RTX 4090        & \textbf{0.86} & 1.72 & 4.30 & 8.60 & 17.20 \\
    J. Nano         & \textbf{35.57} & 71.14 & 177.85 & 355.70 & 711.40 \\
    J. Orin Nano    & \textbf{6.73} & 13.46 & 33.65 & 67.30 & 134.60 \\
    \bottomrule
  \end{tabular*}
\end{table}
Training samples $t$ uniformly over the \num{1000}-step diffusion schedule. At inference, a single model evaluation ($K_{\mathrm{inf}}{=}1$) from a Gaussian candidate yields the single-pass forecaster used throughout the main experiments. Increasing $K_{\mathrm{inf}}$ from \num{1} to \num{20} provides no meaningful accuracy improvement: Seen ATE remains within \qtyrange{3.84}{3.86}{\meter} and Unseen ATE remains \qty{4.88}{\meter}, while FLOPs and latency increase approximately linearly from \qty{1.28}{\giga\FLOPS}/\qty{0.86}{\ms} to \qty{25.55}{\giga\FLOPS}/\qty{17.20}{\ms}. We therefore use $K_{\mathrm{inf}}{=}1$ and interpret diffusion primarily as a training mechanism rather than an iterative refinement procedure. Removing diffusion-style noisy-input training while retaining the same forecaster architecture, prediction target, and remaining objectives increases Seen ATE from \qty{3.84}{\meter} to \qty{4.92}{\meter} and Unseen ATE from \qty{4.88}{\meter} to \qty{5.68}{\meter}. This shows that noisy-input training helps relative to no corruption, without distinguishing the diffusion schedule from generic noise augmentation.

\subsection{Computation Analysis}
\begin{table}[t]
    \centering
    \begin{threeparttable}
        \caption{\textbf{Complexity:} compares FLOPs/MACs and latency per forward pass on server and edge hardware.}
        \label{tab:computational_comparison}
        \footnotesize
        \renewcommand{\arraystretch}{0.92}
        \setlength{\tabcolsep}{1.5pt}
        \begin{tabular*}{\columnwidth}{@{}l @{
                        \extracolsep{\fill}} ccccc@{}}
            \toprule
            \textbf{Method}
            & \textbf{FLOPs}
            & \textbf{MACs}
            & \textbf{RTX 4090}
            & \textbf{J. Nano}
            & \textbf{J. Orin Nano} \\
            \midrule
            Naive Integration
            & -- & -- & 1.06$^{\ddagger}$ & 19.44$^{\ddagger}$ & 5.03$^{\ddagger}$ \\
            PDR
            & -- & -- & 0.01$^{\ddagger}$ & 0.17$^{\ddagger}$ & 0.04$^{\ddagger}$ \\
            IONet
            & 401.32M & 118.39M & 1.36 & 19.03 & 4.55 \\
            TLIO
            & 175.35M & 87.45M & 0.42 & 11.38 & 5.02 \\
            RoNIN-ResNet
            & 716.63M & 357.56M & 1.31 & 41.83 & 17.21 \\
            RoNIN-LSTM
            & 164.36M & 0.62M & 1.03 & 62.20 & 14.22 \\
            RoNIN-TCN
            & 538.60M & 267.76M & 0.47 & 5.37 & 1.55 \\
            CTIN
            & 515.69M & 256.31M & 0.51 & 9.15 & 2.92 \\
            DiffusionIMU
            & 196.00G & 97.57G & 118.14 & 5928 & 920.45 \\
            iMoT
            & 560.49M & 279.40M & 0.69 & 13.21 & 4.62 \\
            EqNIO
            & 839.94M & 419.03M & 1.10 & 51.45 & 9.62 \\
            \textbf{PRIME}
            & 1.28G & 637.29M & 0.86 & 35.57$^{*}$ & 6.73 \\
            \bottomrule
        \end{tabular*}
        \begin{tablenotes}
            \footnotesize
            \item[] $^{*}$Jetson Nano uses the opset-14 export for compatibility, while all other platforms use the opset-18 export.
            \item[] $^{\ddagger}$Classical approaches are CPU-only; no ONNX/GPU timing applies.
        \end{tablenotes}
    \end{threeparttable}
\end{table}
For timing, PRIME uses a single model evaluation with $K_{\mathrm{inf}}{=}1$. All inference uses ONNX FP32 batch-\num{1} (\num{200} timed runs after warm-up, fixed clocks); the power-mode sweep is in \autoref{tab:prime_orin_clock}, achiving \qty{6.86}{\ms} latency at \qty{15}{\watt} or above.

\autoref{tab:computational_comparison} evaluates computational efficiency on the RTX 4090 server platform and the J. Nano and J. Orin Nano edge platforms using ONNX~\cite{onnx}. PDR$^{\dagger}$ is buffer-bound on step detection, so the tabulated cost understates downstream delay. All methods share the same $\mathbb{R}^{6\times100}$ IMU input (\qty{1}{\second}, \qty{100}{\hertz}); native output shapes and model sizes are listed in \autoref{tab:ronin_comprehensive}. Latency is measured with ONNX Runtime as above; diffusion effective latency is single-pass latency times inference steps. Raw inference latency and forecast availability measure different properties. Causal estimators update as measurements arrive, whereas PRIME produces the subsequent sequence beforehand. We therefore report single-pass latency and output dimensionality separately, rather than counting \num{100} sequential online estimates as \num{100} passes. DiffusionIMU is the exception: its original inference performs \num{100} iterative steps, totaling \qty{196.00}{\giga\FLOPS} and \qty{920.45}{\ms} on the Orin Nano (\qty{1.96}{\giga\FLOPS} / \qty{9.20}{\ms} single-step). Relative to the closest accuracy competitor, EqNIO-F, PRIME replaces a single-displacement output with a dense \num{100}-sample translational preview plus auxiliary angular rate, while using \qty{47}{\percent} fewer parameters (\qty{2.68}{\Mparam} vs.\ \qty{5.03}{\Mparam}) and \qty{30}{\percent} lower Orin Nano latency (\qty{6.73}{\ms} vs.\ \qty{9.62}{\ms}).

PRIME is not the minimum-latency model in \autoref{tab:computational_comparison}: RoNIN-TCN and CTIN need \qty{1.55}{\ms} and \qty{2.92}{\ms} on the Orin Nano versus PRIME's \qty{6.73}{\ms}. The deployment result therefore shows the feasibility of dense six-channel forecasting within millisecond edge budgets. While RoNIN-TCN and CTIN achieve faster inference, they either sacrifice accuracy or increase latency by performing posterior inference, which inevitably reduces responsiveness.

\begin{figure}[t]
    \centering
    \begin{tikzpicture}
        \foreach \m/\x in {0/0, 2/0.72, 4/1.44, 6/2.16, 8/2.88, 10/3.60, 12/4.32, 14/5.04, 16/5.76, 18/6.48} {
            \draw[primeNavy!10] (\x,-0.15) -- (\x,5.35);
            \node[anchor=north,font=\scriptsize,text=black] at (\x,-0.18) {\m};
        }
        \foreach \a/\y in {3.5/0, 4.0/0.65, 4.5/1.30, 5.0/1.95, 5.5/2.60, 6.0/3.25, 6.5/3.90, 7.0/4.55, 7.5/5.20} {
            \draw[primeNavy!10] (0,\y) -- (6.48,\y);
            \node[anchor=east,font=\scriptsize,text=black] at (-0.10,\y) {\a};
        }
        \node[anchor=north,font=\scriptsize,text=black] at (3.24,-0.48) {Latency on Jetson Orin Nano 15\,W (ms)};
        \node[rotate=90,anchor=south,font=\scriptsize,text=black] at (-0.85,2.60) {Mean forecasting ATE (m)};
        \draw[primeNavy,dashed,thick] (3.60,-0.15) -- (3.60,5.35);
        \node[anchor=south,font=\scriptsize,text=black] at (3.60,5.42) {real-time (10\,ms)};
        \fill[fill=primeCyan,fill opacity=0.45,draw=primeSignal] (0.558,4.973) circle (7.27pt);
        \node[font=\scriptsize,text=black] at (0.558,4.973) {RoNIN-TCN};
        \fill[fill=primeCyan,fill opacity=0.45,draw=primeSignal] (1.051,3.192) circle (7.11pt);
        \node[font=\scriptsize,text=black] at (1.051,3.192) {CTIN};
        \fill[fill=primeCyan,fill opacity=0.45,draw=primeSignal] (1.418,3.388) rectangle (1.858,3.828);
        \node[font=\scriptsize,text=black] at (1.638,3.608) {IONet};
        \fill[fill=primeCyan,fill opacity=0.45,draw=primeSignal] (1.403,3.023) rectangle (1.923,3.543);
        \node[font=\scriptsize,text=black] at (1.663,3.283) {iMoT};
        \fill[fill=primeCyan,fill opacity=0.45,draw=primeSignal] (1.662,1.974) rectangle (1.952,2.264);
        \node[font=\scriptsize,text=black] at (1.807,2.119) {TLIO};
        \fill[fill=primeCyan,fill opacity=0.45,draw=primeSignal] (3.145,0.949) rectangle (3.781,1.585);
        \node[font=\scriptsize,text=black] at (3.463,1.267) {EqNIO};
        \fill[fill=primeCyan,fill opacity=0.45,draw=primeSignal,dashed] (3.313,2.229) circle (13.83pt);
        \node[font=\scriptsize,text=black] at (3.313,2.229) {DiffIMU$^{\S}$};
        \fill[fill=primeCyan,fill opacity=0.45,draw=primeSignal] (5.119,2.392) circle (4.00pt);
        \node[font=\scriptsize,text=black] at (5.119,2.392) {RoNIN-LSTM};
        \fill[fill=primeCyan,fill opacity=0.45,draw=primeSignal] (5.902,2.813) rectangle (6.490,3.401);
        \node[font=\scriptsize,text=black] at (6.196,3.107) {RoNIN-ResNet};
        \fill[fill=primeSteel,draw=primeSteel,thick] (2.423,1.112) circle (11.20pt);
        \node[font=\scriptsize\bfseries,text=white] at (2.423,1.112) {PRIME};
        \draw[-{Stealth},thick,primeNavy] (6.30,1.55) -- (5.35,0.85);
        \node[anchor=east,font=\scriptsize\itshape,text=black] at (5.65,1.20) {better};
        \fill[fill=white,draw=primeSignal] (3.90,3.58) rectangle (6.48,5.30);
        \node[anchor=west,font=\scriptsize,text=black] at (4.05,5.05) {bubble area $\propto$ FLOPs};
        \fill[fill=primeCyan,fill opacity=0.45,draw=primeSignal] (4.35,4.50) circle (9.88pt);
        \node[anchor=west,font=\scriptsize,text=black] at (4.72,4.50) {1\,G};
        \fill[fill=primeCyan,fill opacity=0.45,draw=primeSignal] (4.35,3.85) circle (4.42pt);
        \node[anchor=west,font=\scriptsize,text=black] at (4.50,3.85) {200\,M};
        \fill[fill=primeCyan,fill opacity=0.45,draw=primeSignal] (5.50,4.50) circle (4.5pt);
        \node[anchor=west,font=\scriptsize,text=black,text height=1.7ex,text depth=0.7ex] at (5.66,4.50) {dense};
        \fill[fill=primeCyan,fill opacity=0.45,draw=primeSignal] (5.342,3.692) rectangle (5.658,4.008);
        \node[anchor=west,font=\scriptsize,text=black,text height=1.7ex,text depth=0.7ex] at (5.66,3.85) {sparse};
    \end{tikzpicture}
    \caption{\textbf{Tradeoff:} PRIME alone sits in the low-latency, low-error corner (circles: dense output; squares: sparse; $^{\S}$: single-pass latency).}
    \label{fig:tradeoff}
\end{figure}
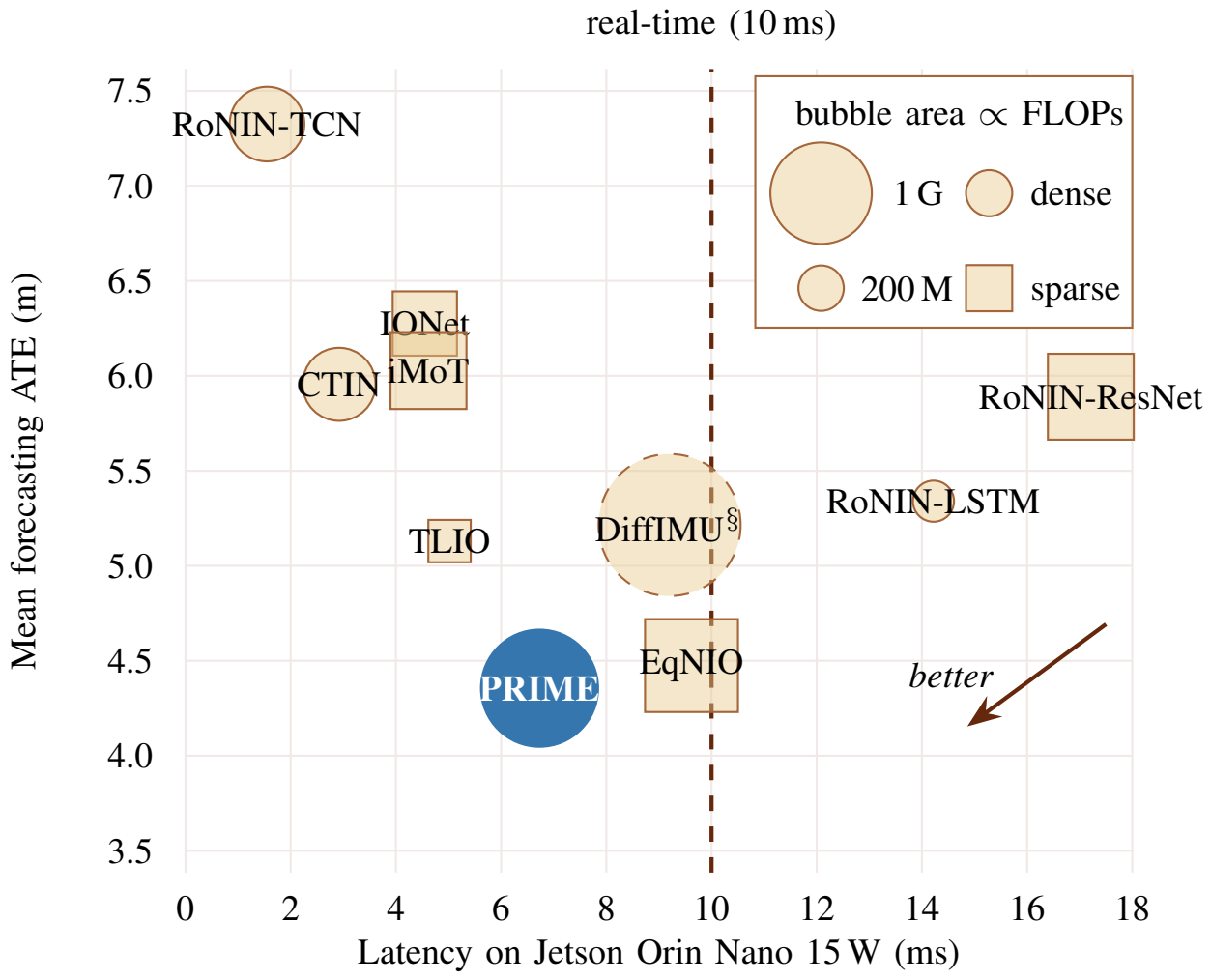

We benchmark PRIME across the four Orin Nano power modes; \autoref{tab:prime_orin_clock} lists mean, 99th-percentile, and max latencies under locked clocks. At \qty{15}{\watt}, the \qty{6.84}{\ms} p99 and \qty{6.86}{\ms} maximum both remain below one \qty{10}{\ms} period of the \qty{100}{\hertz} IMU stream. All \num{200} measured model evaluations therefore meet this deadline, with at least \qty{3.14}{\ms} observed slack and only \qty{0.13}{\ms} between mean and maximum latency. Under the measured inference protocol, PRIME can refresh its complete dense preview at sensor rate; acquisition, preprocessing, and downstream control are outside this timing boundary. \autoref{fig:tradeoff} plots latency against mean forecasting ATE (Seen/Unseen average) and single-pass FLOPs.
\begin{table}[t]
    \centering
    \vspace*{5pt}
    \begin{threeparttable}
    \caption{\textbf{Power modes:} latency halves from 7\,W to 15\,W with diminishing returns at higher budgets.}
    \label{tab:prime_orin_clock}
    \footnotesize
    \renewcommand{\arraystretch}{0.92}
    \setlength{\tabcolsep}{2.0pt}
    \begin{tabular*}{\columnwidth}{@{}l @{\extracolsep{\fill}} cccc@{}}
        \toprule
         & \textbf{7\,W} & \textbf{15\,W} & \textbf{25\,W} & \textbf{MAXN\_SUPER} \\
        \midrule
        CPU (MHz) & 960$^{\star}$ & 1497 & 1344 & 1728 \\
        GPU (MHz) & 408 & 612 & 918 & 1020 \\
        EMC (MHz) & 2133 & 2133 & 3199 & 3199 \\
        Latency mean (ms) & 13.41 & 6.73 & 5.64 & 4.88 \\
        Latency p99 (ms) & 13.50 & 6.84 & 5.80 & 4.96 \\
        Latency max (ms) & 13.53 & 6.86 & 5.81 & 4.96 \\
        Throughput (windows/s) & 74.6 & 148.6 & 177.3 & 204.9 \\
        \bottomrule
    \end{tabular*}
    \begin{tablenotes}
        \footnotesize
        \item[] $^{\star}$7\,W mode uses 4/6 CPU cores.
    \end{tablenotes}
    \vspace*{-5pt}
    \end{threeparttable}
\end{table}

\section{Discussion}
\label{sec:discussion}
This work addresses the prediction layer rather than a particular planner or controller. PRIME predicts the subsequent \qty{1}{\second} ego-motion sequence before the corresponding IMU measurements are acquired, whereas causal estimators recover current motion as measurements arrive. PRIME's unique top-three ranking across every Hybrid dataset-- metric pair, and its measured sensor-rate model inference identify an accuracy--availability operating point not captured by any result alone. Evaluating the predictor directly isolates these properties from application-specific controller dynamics, objectives, and tuning. On the Orin Nano at \qty{15}{\watt}, every measured inference meets the \qty{10}{\ms} deadline with low observed timing variation, making the complete \num{100}-frame preview compatible with real-time integration as an upstream trajectory prior~\cite{isleyen2023feedback,degroot2024probabilistic,li2026causal}. This model-level evidence does not constitute a formal worst-case execution-time guarantee for an end-to-end control stack.
The ablations target the two training mechanisms for which we make component-level claims. With architecture and remaining objectives fixed, removing noisy-input training raises Seen/Unseen ATE from \qty{3.84}{\meter}/\qty{4.88}{\meter} to \qty{4.92}{\meter}/\qty{5.68}{\meter}, while removing adversarial regularization raises them to \qty{6.77}{\meter}/\qty{7.54}{\meter}. Thus both mechanisms materially improve forecasting under the fixed PRIME architecture. Architecture choice is evaluated at the system level against recurrent, convolutional, residual, transformer, diffusion, and equivariant forecasting adaptations under the same future-window target; these comparisons support the complete PRIME system without attributing the system-level gain to Mamba-2 alone.

The angular-rate channel is auxiliary rather than a separate accuracy claim. Integrated orientation on Hybrid remains coarse ($1.97 \pm 0.31$ \si{\radian} ATE) as shown in \autoref{tab:orientation_limitation}, so the paper's quantitative claims are within positioning forecasting. The Hybrid data are also pedestrian-heavy; this is why \autoref{tab:hybrid_comparison} reports trajectory-weighted results together with dataset-wise results and dataset-macro averages. These scope boundaries leave the central result unchanged: one IMU-only model forecasts dense future translational ego-motion across pedestrian and quadruped regimes under a common protocol.
\begin{table}[t]
    \centering
    \vspace*{5pt}
    \caption{\textbf{Orientation error:} reports hybrid radian errors under the \autoref{tab:hybrid_comparison} protocol.}
    \label{tab:orientation_limitation}
    \footnotesize
    \begin{tabular*}{\columnwidth}{@{}l @{\extracolsep{\fill}} cc@{}}
        \toprule
        \textbf{Dataset} & \textbf{ATE (rad)} & \textbf{RTE (rad)} \\
        \midrule
        GrandTour & $1.38 \pm 0.44$ & $0.85 \pm 0.44$ \\
        RoNIN Seen & $2.08 \pm 0.21$ & $1.82 \pm 0.29$ \\
        RoNIN Unseen & $2.08 \pm 0.21$ & $1.80 \pm 0.28$ \\
        TLIO & $1.88 \pm 0.30$ & $1.78 \pm 0.51$ \\
        Average & $1.97 \pm 0.31$ & $1.74 \pm 0.44$ \\
        \bottomrule
    \end{tabular*}
    \vspace*{-5pt}
\end{table}

\section{Conclusion}
\label{sec:conclusion}
In this paper, we introduced PRIME for dense subsequent-window inertial motion forecasting, producing a complete future platform linear-velocity sequence from the preceding IMU window in one model evaluation, with angular rate used as an auxiliary output. On a target for which all \num{18} displayed baseline Rep.-to-Fore. comparisons deteriorate, PRIME is near-best on RoNIN Seen and best on RoNIN Unseen. With one shared pedestrian--quadruped checkpoint, it is the only method ranked within the top three reported means across every Hybrid dataset-- metric pair, achieves the lowest RTE on all three datasets, and improves both dataset-macro ATE and RTE over EqNIO-F. The same checkpoint attains the best GrandTour ATE/RTE. On a Jetson Orin Nano at \qty{15}{\watt}, all \num{200} measured runs produce the \num{100}-frame forecast within one \qty{10}{\ms} IMU period (\qty{6.73}{\ms} mean, \qty{6.86}{\ms} maximum). Together, these results establish dense future ego-motion forecasting as a practical deadline-compatible prediction primitive for IMU-only robotic systems.


\end{document}